\documentclass[letterpaper, 10 pt, conference]{ieeeconf}  

\IEEEoverridecommandlockouts                              

\usepackage{amsmath}
\usepackage{amssymb}
\usepackage{url}         
\usepackage{graphicx}    
\usepackage{cuted}       
\usepackage{caption}     
\usepackage{algorithm}   
\usepackage{algpseudocode}
\usepackage{booktabs}    
\usepackage{relsize}     
\newcommand{\stdev}[1]{{\smaller\,($\pm$#1\%)}}
\newcommand{\drop}[1]{\,(-#1\%)}
\usepackage{cite}        
\usepackage{hyperref}
\hypersetup{colorlinks=true, allcolors=black, urlcolor=[rgb]{0.00,0.20,0.55}}

\title{\LARGE \bf
Steer, Refine, and Select: Adapting Generative Policies \\
for Robot Manipulation via Online RL
\vspace{-3mm}}

\author{Yongjae Shin, Seongmin Kim, Jongseong Chae, Jongeui Park, Jeongwoo Park, Youngchul Sung\\
KAIST\\
{\tt\small \{yongjae.shin, ycsung\}@kaist.ac.kr}%
}

\begin{document}
\bstctlcite{IEEEexample:BSTcontrol}

\maketitle

\begin{strip}
\vspace{-9mm}
\centering
\includegraphics[width=0.99\textwidth]{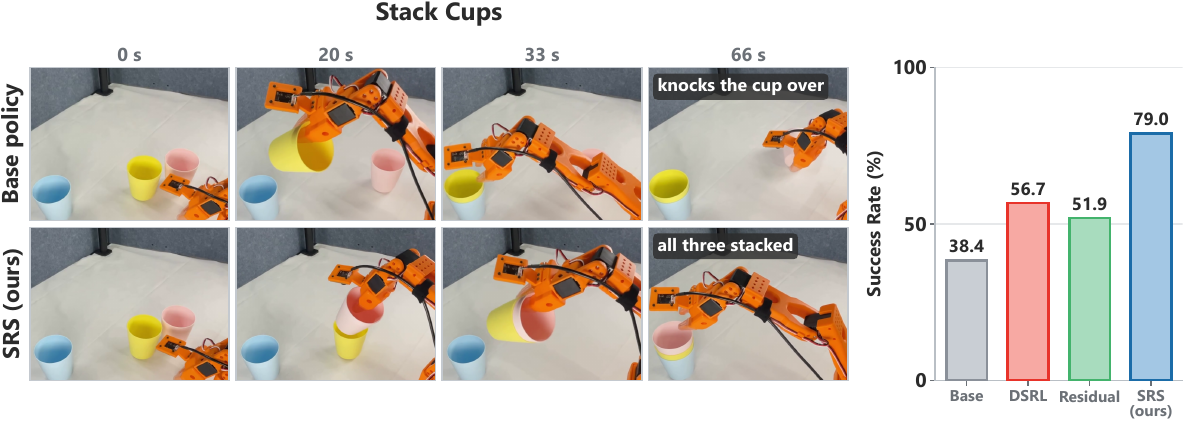}
\vspace{3mm}
\captionof{figure}{SRS keeps a pretrained policy frozen and improves it through online reinforcement learning.
On the real-robot \textit{Stack Cups} task, the base policy knocks a cup over while moving them individually, whereas SRS discovers a novel strategy by stacking the red cup onto the yellow one first and moving both together.
The right figure reports the average success rate over the simulation and real-robot tasks, showing that SRS significantly outperforms previous RL-based methods.}
\label{fig:teaser}
\vspace{7mm}
\end{strip}
\thispagestyle{empty}
\pagestyle{empty}

\begin{abstract}


Pretrained robot policies typically acquire their competence from demonstrations, so adapting such policies to specific tasks by supervised fine-tuning remains bounded in performance by demonstration data, which is expensive to collect.
Reinforcement learning (RL) from task rewards removes such dependence on demonstrations, but training robot policies with RL is computationally expensive and unstable, particularly for those based on generative models. 
Recent approaches circumvent this difficulty by keeping a given policy frozen and training a separate module with RL.
However, the current methods are restricted to the distribution the base policy has learned, yielding limited performance improvement.
In this paper, we propose \textbf{\textit{Steer, Refine, and Select}} (\textbf{SRS}), a new online RL framework for robot policies, which leaves the base policy intact and improves it with supporting modules.
SRS adopts not only steering, as in previous methods, but also refinement and selection to further enhance performance, where refinement generates an action beyond those that the base policy can produce, and selection chooses the more suitable action from two candidate actions: the action the base policy proposes and a refined action built from it.
We demonstrate that SRS consistently outperforms prior RL methods for improving a pretrained policy across standard simulation benchmarks and real-world manipulation tasks.
\end{abstract}

\section{Introduction}

Robot policies that map raw observations directly to low-level actions have recently proven capable of solving a wide range of manipulation tasks~\cite{chi2023diffusion,zhao2023act}.
In particular, vision-language-action (VLA) models~\cite{kim2024openvla,black2024pi0,intelligence2025pi05,pi2025pistar,nvidia2025gr00t,shukor2025smolvla} are pretrained on large-scale data and provide a strong prior over a broad range of robot behaviors.
The standard way to adapt such a model to a specific task is supervised fine-tuning based on expert demonstrations, which are usually collected by human operators.
Such an approach works in cases where large-scale demonstrations are available, but it is impractical for general tasks on which such expert data is difficult to collect.

Reinforcement learning (RL) offers a way to circumvent this limitation by improving the policy from task rewards instead of demonstrations.
Since the policy is updated from the feedback for its own actions, RL can improve the policy beyond the behavior shown in the demonstrations and learn actions more suitable to the task.
Despite these benefits, directly training modern robot policies and VLAs with RL is unstable and computationally expensive.
This difficulty stems from their underlying generative models, such as diffusion~\cite{sohldickstein2015diffusion} or flow matching~\cite{lipman2023flow}, where producing each action requires a long chain of sampling steps~\cite{psenka2024qsm}.

A line of recent works avoids this difficulty by leaving the generative policy untouched and learning a separate module around it.
DSRL~\cite{wagenmaker2025dsrl} improves the base policy by steering the latent variable that the generative model decodes into an action.
By training a policy and a value function in the latent space, the update applies directly to the latent variable without passing through the base policy.
While this improves the base policy without training it, every action is still produced by that policy, so it cannot move beyond the distribution that the base policy represents.
On the other hand, residual RL~\cite{johannink2019residual,ankile2025resip,ankile2025resfit,yuan2024policydecorator,dong2025expo,xu2026rltoken}  improves the base policy by adding an extra action on top of the base action.
This approach likewise leaves the base policy fixed and applies RL only to the policy that produces the added action.  The magnitude of the added action, however, is constrained by a budget fixed in advance, but no single budget fits every state since the required correction varies across states.

In this paper, we propose \textbf{\textit{Steer, Refine, and Select}} (\textbf{SRS}), a new framework that improves a frozen base policy with online RL.
SRS leaves the pretrained base policy untouched, optimizing it in the latent space (\emph{steer}) while correcting its proposed actions in the action space (\emph{refine}).
The steered and refined actions are then compared by their action values, dynamically executing the candidate with the higher value (\emph{select}).
In this way, SRS improves the policy beyond the limit of the action distribution the base policy has learned.

We evaluate SRS on two standard manipulation benchmarks, LIBERO~\cite{liu2023libero} and SimplerEnv~\cite{li2024simplerenv}, and additionally on two real-world manipulation tasks performed with an SO-101 arm~\cite{knight2024soarm}.
In every setting, SRS outperforms prior RL-based approaches in terms of improving a pretrained policy, as summarized in Fig.~\ref{fig:teaser}.
The gain results from refinement, which extends the behavior beyond the base policy behavior, and from selection, which decides whether the refined behavior is worth executing.

Our contributions are summarized as follows:
\begin{itemize}
\item We propose SRS, a new framework for improving frozen generative policies by steering the latent it consumes, refining the action it produces, and selecting from two resulting actions by their action values at every step.

\item We evaluate the method on two simulation benchmarks and on two manipulation tasks with a physical arm, demonstrating that our method outperforms prior RL methods for improving frozen robotic policies.

\item We compare the behavior SRS yields against that the baseline does, and show that SRS produces actions outside the distribution of the base policy, and refinement together with selection accounts for much of the gain.
\end{itemize}

\section{Related Work}
\label{sec:related}

\subsection{Generative Policies for Robotics}

Learning a robot policy from demonstrations requires modeling the multimodal distribution of diverse behaviors that the demonstrations contain.
Many works therefore use a generative model as the policy, commonly based on diffusion~\cite{sohldickstein2015diffusion} or flow matching~\cite{lipman2023flow}.
The same formulation underlies vision-language-action (VLA) models, which serve as recent foundation models for robotics~\cite{black2024pi0,intelligence2025pi05,pi2025pistar,nvidia2025gr00t,shukor2025smolvla}.
A VLA model builds an action model on top of a pretrained vision-language backbone, and maps vision, language, and the state of the robot to an action.
Such a model is pretrained on large heterogeneous robot corpora~\cite{khazatsky2024droid}, and is specialized to a target task by supervised fine-tuning.
Our method takes such a pretrained VLA model as the frozen base policy and further improves it online with RL on a single target task.

\subsection{Reinforcement Learning for Generative Policies}

As generative policies such as diffusion or flow matching have become the standard choice, several works have proposed improving them with RL instead of behavior cloning~\cite{wang2023dql,park2025fql,ren2024dppo,psenka2024qsm,liu2025flowgrpo}.
However,  training such a policy directly from reward is difficult because generating an action with diffusion or flow matching requires several forward passes through the model in an iterative sampling procedure.
The same difficulty applies to VLA models, which share the same model structure. A range of methods have recently been proposed to address this difficulty~\cite{chen2025pirl,lyu2025rlft,li2026simplevla,lu2025vla,chen2025conrft,hu2025flare,liu2025whatcanrl,mark2024policyagnostic,deng2025survey}.  Furthermore, 
as a VLA model involves far more parameters than a single-task policy, updating it requires substantially more computation. In addition, it is difficult to anticipate the behavior of the VLA policy while its weights are varying during update, and this makes online training unstable~\cite{guo2025irevla}.
SRS effectively solves these issues by improving the given base VLA policy without updating it directly but with steering, refinement and selection to maintain the computation low and the training stable to be carried out with online RL.

\subsection{Improving Frozen Policies}

As noted in the previous section, training a policy built on a generative model directly with RL has difficulties.
Recent work has therefore proposed ways of applying RL while avoiding the training of the base policy.
Among these, steering obtains a good action within the distribution of the given base policy, either by optimizing in the latent space~\cite{wagenmaker2025dsrl} or by choosing among the several candidates the base policy produces~\cite{nakamoto2024vgps,kwok2025robomonkey,kwok2026verification}.
Since these actions come from the base policy, however, such methods cannot carry out a behavior that the base policy has not learned.
Another line of work adds a residual action to the action the base policy produces, and trains the policy generating the added action with RL~\cite{johannink2019residual,ankile2025resip,ankile2025resfit,yuan2024policydecorator,dong2025expo,xu2026rltoken,xiao2026pld}.
Such a correction can leave the distribution of the base policy, but its magnitude is constrained by a budget fixed in advance.
As the required correction varies across states, no single budget fits every state.
Several recent methods combine steering with the residual method to take advantage of both~\cite{su2026rfs,zhu2026usr}, but they apply  residual addition at every step without considering the base action, so inaccurate correction can be executed depending on the learning stage.
SRS instead refines the entire action rather than adding a small increment to the base action, and executes the refined action based on its action value, so that the correction is applied only when it is better than the base action.

\section{Preliminaries}

\begin{figure*}[t]
\centering
\includegraphics[width=0.925\textwidth]{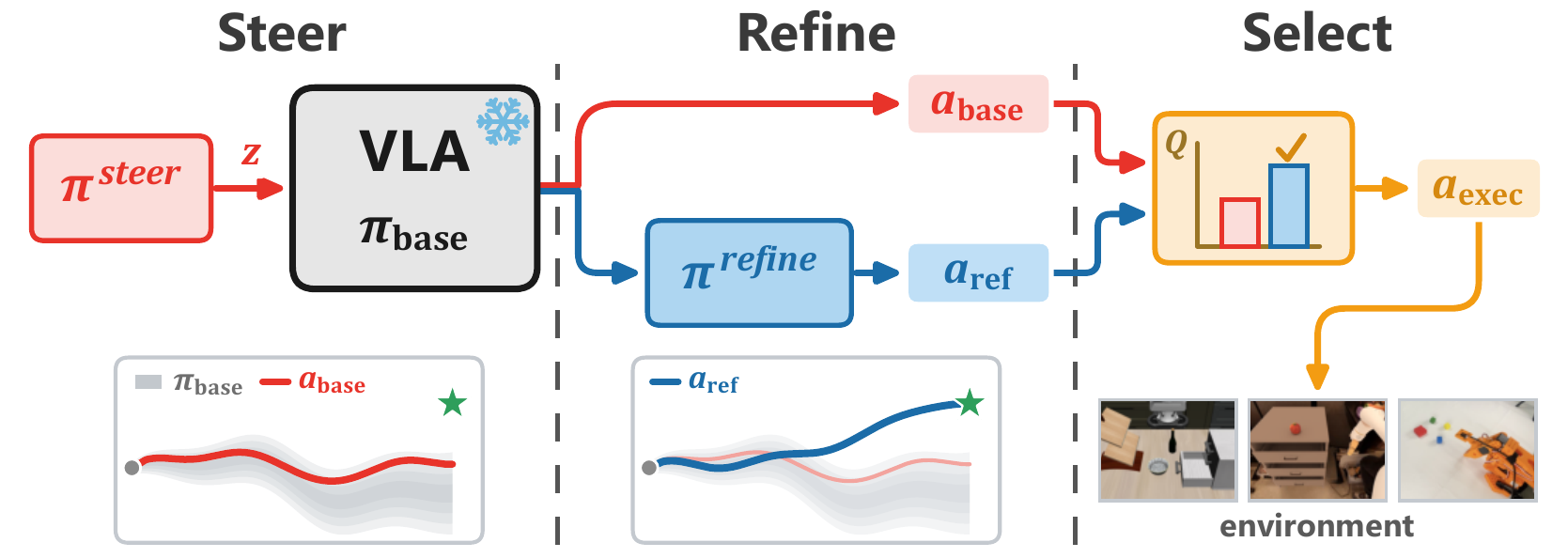}
\caption{Overview of SRS, where $\pi^{steer}$ and $\pi^{refine}$ denote the
latent policy $\pi_{\phi_z}$ and the refine policy $\pi_{\phi_a}$.
\emph{Steer} optimizes the latent variable to guide the frozen base policy without modifying its weights.
\emph{Refine} modifies the proposed base action into a second candidate via RL-based value maximization.
\emph{Select} compares the two actions by their action values and executes the one with the higher value.}
\label{fig:method}
\vspace{-3mm}
\end{figure*}

\subsection{Problem Setting}

We consider a Markov decision process $\mathcal{M} = (\mathcal{S}, \mathcal{A}, r, \rho, P, \gamma)$~\cite{sutton2018rl}, where $\mathcal{S}$ is the state space, $\mathcal{A}$ is the action space, $r(s,a) : \mathcal{S} \times \mathcal{A} \rightarrow \mathbb{R}$ is the reward function, $\rho \in \Delta(\mathcal{S})$ is the initial state distribution, $P(s' \mid s,a) : \mathcal{S} \times \mathcal{A} \rightarrow \Delta(\mathcal{S})$ is the transition kernel, and $\gamma \in [0,1]$ is the discount factor.
A policy $\pi(a\mid s) : \mathcal{S} \rightarrow \Delta(\mathcal{A})$ produces an action from the state. An episode proceeds by starting from an initial state drawn from $\rho$, letting the policy produce an action at each state, and letting the transition kernel yield the next state.

The value function of a policy estimates the expected discounted return of the behavior that the policy produces:
\begin{equation}
  Q^{\pi}(s,a) = \mathbb{E}_{\pi, P}\!\left[\, \sum_{t=0}^{\infty} \gamma^{t} r(s_t, a_t) \;\middle|\; s_0 = s,\; a_0 = a \right],
  \label{eq:q}
\end{equation}
and the goal of RL is to find a policy that maximizes the expected return:
\begin{equation}
  \max_{\pi} \; \mathbb{E}_{s_0 \sim \rho,\, \pi,\, P}\!\left[\, \sum_{t=0}^{\infty} \gamma^{t} r(s_t, a_t) \right].
  \label{eq:objective}
\end{equation}

\subsection{Vision-Language-Action Models}

We consider the setting in which a pretrained policy is given, and we aim to improve it with RL towards the objective in~\eqref{eq:objective}.
As the pretrained policy, we take a VLA model~\cite{intelligence2025pi05,nvidia2025gr00t}, which is trained on large-scale data and thereby carries a broad prior over robot behavior.
A VLA model extends a pretrained vision-language model (VLM) with an action model, and maps camera images, the proprioceptive state of the robot, and a language instruction describing the task to the action the robot is to execute.

As such a model is built on flow matching, it generates actions by drawing a latent noise vector $z$ and transforming it through an iterative sampling procedure, which defines the deterministic map
\begin{equation}
  a = \pi_{\mathrm{base}}(s, z).
  \label{eq:base}
\end{equation}
Sampling an action therefore amounts to sampling $z$ and passing it through this map.
The base policy usually draws $z$ from a standard normal distribution, and the distribution of $z$ determines the action distribution of the base policy.
Throughout this paper, we use only forward evaluations of~\eqref{eq:base}, so the base policy is treated as a black box and is fixed.

\subsection{Reinforcement Learning in the Latent Space}

The iterative sampling that flow matching requires makes it difficult to train such a policy directly with RL.
However, since the action of the base policy is determined by the latent vector, RL can be applied in the latent space instead.
DSRL~\cite{wagenmaker2025dsrl} builds on this observation and learns a policy in a latent-action MDP, in which the latent $z$ plays the role of the action and the frozen policy that decodes it is treated as a fixed transformation.
In latent MDP, DSRL introduces a latent policy $\pi_{\phi_z}(\cdot \mid s)$ that emits the latent $z$ for a given state and a latent-space value function $Q_{\theta_z}(s,z)$ that scores it, and trains the two with soft actor-critic~\cite{haarnoja2018sacapps}:
\begin{equation}
  \mathcal{L}(\phi_z)=\mathbb{E}_{\substack{s\sim D,\\z\sim \pi_{\phi_z}}}\left[ - Q_{\theta_z}(s,z) + \alpha \log \pi_{\phi_z}(z\mid s) \right],
  \label{eq:noise-actor}
\end{equation}
\begin{equation}
  \mathcal{L}(\theta_z)=\mathbb{E}_{\substack{(s,z,r,s')\sim\mathcal{D},\\z'\sim\pi_{\phi_z}}}\left[\left( Q_{\theta_z}(s,z) - r - \gamma Q_{\bar{\theta}_z}(s',z') \right)^2 \right]
  \label{eq:noise-critic}
\end{equation}
where $\mathcal{D}$ is the replay buffer, $\alpha$ is the temperature parameter, and $\bar{\theta}_z$ denote the parameters of the target value function.
At deployment, instead of sampling from a standard normal distribution, the latent policy samples $z$ for the current state, which the base policy then transforms into the executed action.

\section{Method}

\begin{figure*}[t]
\centering
\includegraphics[width=0.95\textwidth]{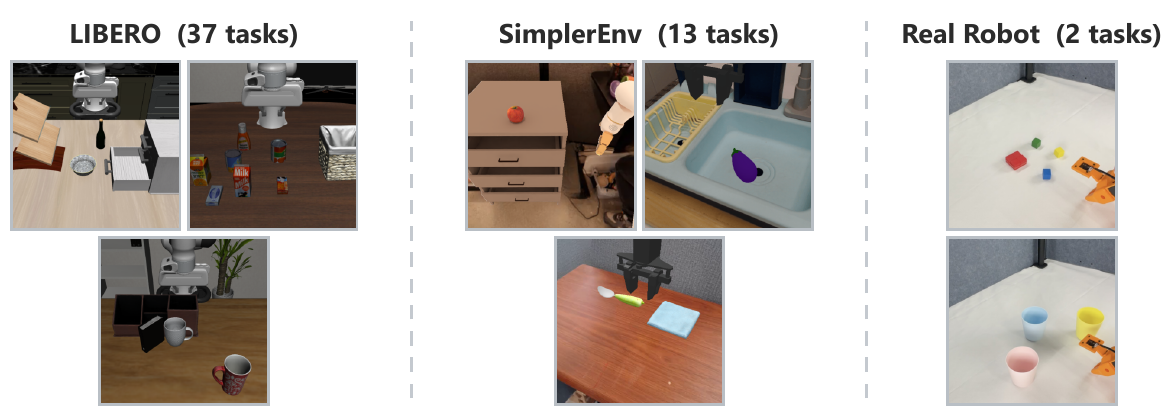}
\caption{Visualization of the simulation benchmarks and the real robot setup used in our evaluation.
\emph{Left:} three of the 37 LIBERO tasks we evaluate on, one from each of the kitchen, living room, and study scenes.
\emph{Middle:} three of the 13 SimplerEnv tasks, one on the Google robot and two on the WidowX arm.
\emph{Right:} the two real robot tasks, \textit{Pick-Place Cube} and \textit{Stack Cups}, performed with an SO-101 arm.}
\label{fig:environments}
\vspace{-3mm}
\end{figure*}

In this section, we present SRS, which improves a given generative policy through online RL.
SRS consists of the following three stages, illustrated in Fig.~\ref{fig:method}.
\begin{itemize}
\item \emph{Steer} optimizes the latent variable through RL to guide the base policy, as in prior work~\cite{wagenmaker2025dsrl}.
\item \emph{Refine} (Section~\ref{sec:refine}) takes the steered action and corrects it directly in the action space through RL, yielding an action that can lie outside the distribution of the base policy.
\item \emph{Select} (Section~\ref{sec:select}) compares the steered action with the refined action by their action values and executes the one with the higher value.
\end{itemize}
The three stages together enable SRS to optimize both inside and outside the distribution of the base policy and choose the appropriate action for the given state.
Since steering adopts the methodology of prior work~\cite{wagenmaker2025dsrl}, we detail the refinement and selection stages in the following subsections.

\subsection{Refine: Beyond the Base Action Distribution}
\label{sec:refine}

Since steering optimizes the latent space that the base policy decodes, the action it produces cannot move beyond the distribution the base policy holds.
To overcome this limitation and improve the policy further, we refine the base action in the action space.
We introduce a refine policy $\pi_{\phi_a}(\cdot \mid s, a_{\mathrm{base}})$ that takes the state and the base action as its input and emits a refined action $a_{\mathrm{ref}}$, together with an action-value function $Q_{\theta_a}(s,a)$ which evaluates $a_{\mathrm{ref}}$.
The refine policy is trained by RL in the action space, maximizing value while anchoring its output to the base action,
\begin{equation}
  \mathcal{L}(\phi_a)=\mathbb{E}_{\substack{(s,a_{\mathrm{base}})\sim\mathcal{D},\\ a_{\mathrm{ref}}\sim\pi_{\phi_a}}}\left[ -Q_{\theta_a}(s,a_{\mathrm{ref}}) + \beta\|a_{\mathrm{ref}} - a_{\mathrm{base}}\|^2 \right].
  \label{eq:refine-actor}
\end{equation}

The anchor balances the distance from the base action against the action value in the objective, so the refine policy moves away from the base action when the gain in value exceeds that distance.
{\em By providing a starting point grounded in a competent base action, the anchor narrows the exploration space and thereby enables sample-efficient learning in the online setting.}
The  action-value function $Q_{\theta_a}(s,a)$ is trained by temporal-difference learning:
\begin{equation}
  \mathcal{L}(\theta_a)=\mathbb{E}_{\substack{(s,a,r,s')\sim\mathcal{D},\\a'_{\mathrm{ref}}\sim\pi_{\phi_a}}}\left[\left( Q_{\theta_a}(s,a) - r - \gamma Q_{\bar{\theta}_a}(s',a'_{\mathrm{ref}}) \right)^2 \right].
  \label{eq:action-critic}
\end{equation}

The objectives of the refine policy and its value function take the same form as the behavior-regularized objectives of offline RL~\cite{fujimoto2021minimalist,wang2023dql,park2025fql}, but they serve a different purpose.
Offline methods regularize in order to keep the policy from leaving a fixed dataset, whereas here the regularizer localizes exploration around an action that already works, and what it anchors to is not a dataset action but the action the base policy proposes for the current state.


\subsection{Select: Value-Gated Execution}
\label{sec:select}

\begin{table*}[t]
\centering
\caption{Performance comparison on the simulation benchmarks and the real robot tasks.}
\label{tab:main}
\normalsize
\setlength{\tabcolsep}{10pt}
\renewcommand{\arraystretch}{1.15}
\begin{tabular}{lccccc}
\toprule
 & \multicolumn{2}{c}{Simulation} & \multicolumn{2}{c}{Real Robot} & \\
\cmidrule(lr){2-3} \cmidrule(lr){4-5}
Method & LIBERO & SimplerEnv & Pick-Place Cube & Stack Cups & Average \\
\midrule
Base policy                        & 33.6\% \stdev{0.8} & 48.2\% \stdev{1.0} & 41.3\% \stdev{2.3}  & 30.7\% \stdev{6.1} & 38.4\% \\
DSRL                               & 67.2\% \stdev{3.4} & 59.8\% \stdev{5.1} & 56.0\% \stdev{8.0}  & 44.0\% \stdev{6.9} & 56.7\% \\
Residual RL                        & 62.0\% \stdev{2.9} & 49.7\% \stdev{2.6} & 46.7\% \stdev{10.1} & 49.3\% \stdev{12.2} & 51.9\% \\
\textbf{SRS (ours)}                & \textbf{80.6\%} \stdev{2.7} & \textbf{71.3\%} \stdev{8.2} & \textbf{85.3\%} \stdev{4.6} & \textbf{78.7\%} \stdev{6.1} & \textbf{79.0\%} \\
\bottomrule
\end{tabular}
\end{table*}

\begin{figure*}[t]
\centering
\includegraphics[width=0.93\textwidth]{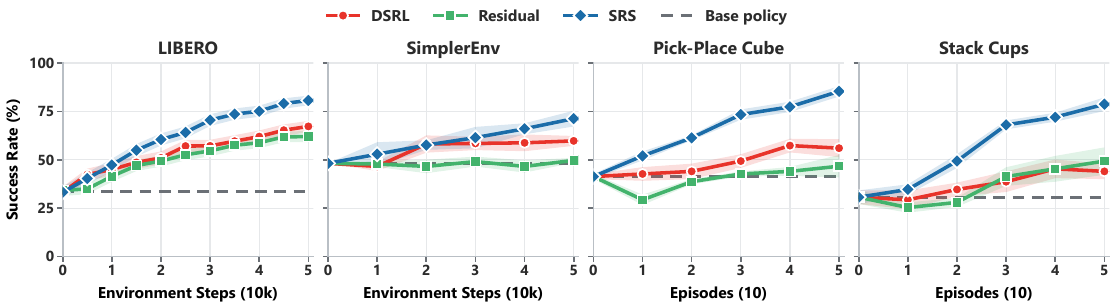}
\caption{Learning curves during online training.
Success rate averaged over tasks and seeds; the shaded band is the standard deviation.}
\label{fig:curves}
\vspace{-3mm}
\end{figure*}

Steering and refinement propose two different actions: $a_{\mathrm{base}}$ from the base policy and $a_{\mathrm{ref}}$ from the refine policy.
The better choice depends on the state, i.e., the base action suffices when the base policy is already competent, whereas the refined action is necessary when the base action struggles.
Rather than relying on a fixed coefficient or schedule, SRS dynamically compares the two candidate actions by their action values and executes the one with the higher value:
\begin{equation}
  a_{\mathrm{exec}} =
  \begin{cases}
    a_{\mathrm{base}} & \text{if } {Q}_{\theta_a}(s, a_{\mathrm{ref}}) \leq {Q}_{\theta_z}(s, z), \\
    a_{\mathrm{ref}}  & \text{otherwise.}
  \end{cases}
  \label{eq:select}
\end{equation}
Consequently, SRS preserves the competence of the pretrained policy while adopting refined actions only when justified by value, enabling sample-efficient online learning.

For the value-gated action selection in \eqref{eq:select} to work, we require the key condition that the two values must be on the same scale, that is, $Q_{\theta_z}(s,z) = Q_{\theta_a}(s,a_{\mathrm{base}})$ for base actions. However, the two value functions are trained independently, so this condition may not hold.
To achieve this value alignment, we replace the temporal-difference loss of~\eqref{eq:noise-critic} and train the latent-space value function by regressing it onto the action-space value function, so that the two candidates are judged on a consistent basis. That is, we set 
\begin{equation}
  \mathcal{L}(\theta_z) = \mathbb{E}_{(s,z,a_{\mathrm{base}})\sim\mathcal{D}}
  \left[\left( Q_{\theta_z}(s,z) - \mathrm{sg}\big[Q_{\theta_a}(s, a_{\mathrm{base}})\big] \right)^2 \right],
  \label{eq:alias}
\end{equation}
where $a_{\mathrm{base}} = \pi_{\mathrm{base}}(s,z)$ is the base action stored with $z$ and $\mathrm{sg}[\cdot]$ denotes a stop-gradient operator.
This resembles the noise-aliasing variant of DSRL~\cite{wagenmaker2025dsrl}, but differs in that we use it to place the two value functions on one scale rather than to generalize the latent-space value function.
Since the base policy is a deterministic map from a latent to an action, this makes the latent-space value function report the value of the action that the latent corresponds to, and the comparison in~\eqref{eq:select} becomes a comparison of two actions evaluated on one value function.

\section{Experiments}

We evaluated  SRS to verify that it is an effective way to improve frozen VLA models with online RL.
Our experiments were organized to answer three questions.
\begin{itemize}
\item How effectively does SRS improve upon the frozen base policy and prior adaptation methods? (Section~\ref{sec:results})
\item Can SRS successfully execute behaviors that lie outside the action distribution of the base policy? (Section~\ref{sec:analysis})
\item How critical are the design choices in the select stage? (Section~\ref{sec:ablation})
\end{itemize}

\subsection{Experiment Setup}

\subsubsection{Benchmarks and Tasks}

We evaluated SRS on two simulation benchmarks and on two real-robot tasks.
In the simulation, we used LIBERO~\cite{liu2023libero} and SimplerEnv~\cite{li2024simplerenv}.
LIBERO is a tabletop manipulation benchmark; from the 90 tasks in the LIBERO-90 suite, we filtered down to the 37 tasks where the base policy's success rate exceeds 0\% and remains below 95\%.
SimplerEnv is a simulation suite built to reproduce real-robot evaluation of generalist manipulation policies, and we evaluated on its 13 tasks defined on the WidowX and Google robot embodiments.
For the real-robot experiments, we used an SO-101 arm~\cite{knight2024soarm} on two manipulation tasks, \emph{Pick-Place Cube} and \emph{Stack Cups}.
In \emph{Pick-Place Cube}, the arm has to pick the blue cube from among several cubes on the table and place it on top of a block assembled from four red ones.
In \emph{Stack Cups}, it has to stack three cups in order, which requires two successive pick-and-place motions and is therefore the longer-horizon task.
Every benchmark or task provides sparse rewards, and on the real robot, success and failure were judged by a human operator under identical criteria~\cite{luo2025serl,luo2025hilserl}.

\subsubsection{Baselines}

\begin{figure*}[t]
\centering
\includegraphics[width=0.9\textwidth]{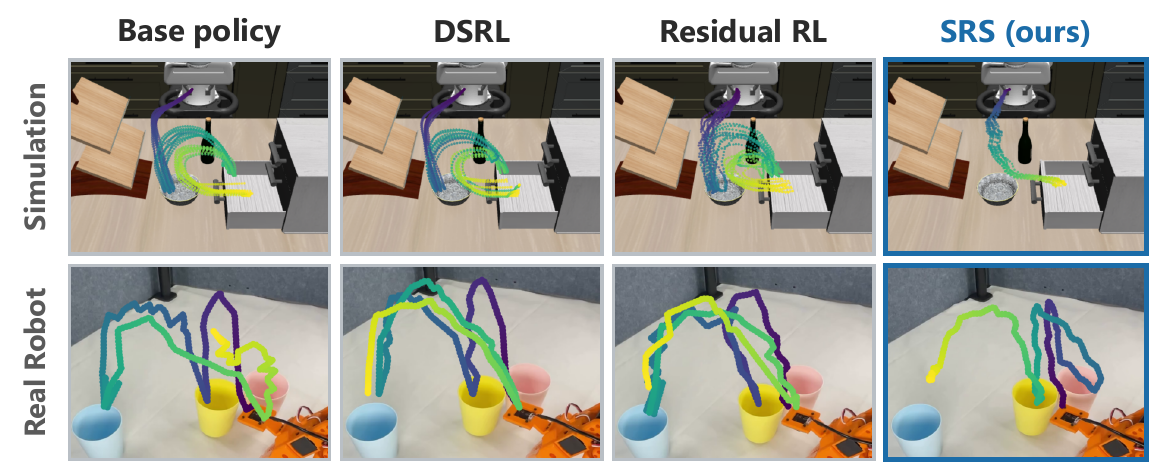}
\caption{Qualitative comparison of the execution trajectories. Each panel overlays the end-effector trace. \emph{Top:} simulation. \emph{Bottom:} the real robot. The base policy and the two baselines put the bowl into the drawer before closing it and stack the cups one at a time, while SRS closes the drawer directly and moves the yellow and red cups together onto the blue one.}
\label{fig:strategy}
\vspace{-3mm}
\end{figure*}

On a given task, all methods are built upon an identical frozen VLA model to isolate the effect of each adaptation strategy.
In simulation, we adopted the publicly released checkpoint\footnote{Checkpoints:
\href{https://github.com/Physical-Intelligence/openpi}{LIBERO},
\href{https://huggingface.co/nvidia/GR00T-N1.7-SimplerEnv-Bridge}{SimplerEnv-WidowX},
\href{https://huggingface.co/nvidia/GR00T-N1.7-SimplerEnv-Fractal}{SimplerEnv-Google}.},
and on the real robot, we collected 50 demonstrations per task and post-trained GR00T-N1.7~\cite{nvidia2025gr00t} on them.
We compare SRS against previous methods that improve a given VLA model with RL without training the VLA model itself.
\begin{enumerate}
\renewcommand{\labelenumi}{\alph{enumi})}
\item \textbf{Base policy}: The frozen policy on its own, with no additional mechanism, drawing its latent from a standard normal distribution.
\item \textbf{DSRL}~\cite{wagenmaker2025dsrl}: A policy trained by RL in the latent space samples the latent, which the base policy then decodes into the executed action.
\item \textbf{Residual RL}~\cite{ankile2025resfit}: A policy trained by RL in the action space adds a bounded term to the base action, whose scale we tune for each benchmark.
\end{enumerate}

\subsubsection{Evaluation Protocol}

\label{sec:protocol}

Within a given environment, every method followed the same protocol.
Training started from the same base policy with the same online interaction budget, 50k environment steps in simulation and 50 episodes on the real robot, and the hyperparameters of every method were tuned under the same budget.
Each policy was evaluated over 50 trials per task in simulation and 25 on the real robot, with real-world trials conducted from identical initial states across all methods.
We ran four seeds in simulation and three on the real robot, and report the mean success rate across seeds with the standard deviation.

\subsection{Results}
\label{sec:results}

Table~\ref{tab:main} compares SRS against the baselines on the simulation benchmarks and on the real robot tasks.
SRS attains the highest success rate in every setting, raising the base policy from 33.6\% to 80.6\% on LIBERO and from 30.7\% to 78.7\% on \emph{Stack Cups}, the hardest of our tasks for the base policy.
Among the baselines, DSRL improves upon the base policy through online RL, but its improvement remains limited because all generated actions are still confined to the base policy's distribution.
Residual RL also enhances the base policy, but achieves only modest gains because a fixed residual budget cannot accommodate the varying corrections required across states.
In contrast, SRS learns actions beyond the base distribution through refinement and dynamically executes them, thereby achieving superior performance over both baselines.

Figure~\ref{fig:curves} shows how performance develops over the course of online RL: the average performance over the 37 tasks of LIBERO and the 13 tasks of SimplerEnv in the case of simulation, and the performance of each task in the case of real robot experiments with both averaged over multiple seeds.
The curve of SRS rises monotonically on all four benchmarks and tasks as time elapses.
The baselines improve with online training as well, but the curves of the baselines do not catch up to the enhancement rate of SRS from the early state and the gap becomes large at the later state of training. Interestingly, the curves of Residual RL show a small drop early in online training. This is because the residual RL policy is not trained yet in the early stage, and the resulting added action is not good for overall performance. On the contrary, SRS improves steadily from the beginning, which indicates that combining refinement with value-based selection eliminates such detriment in the early stage and 
allows stable learning in the online setting.

\subsection{Analysis}
\label{sec:analysis}

\subsubsection{Behavior Beyond the Base Policy}
\label{sec:behavior}

A key contribution of SRS is that the refinement stage enables the policy to generate actions beyond the distribution of the base policy.
To inspect this qualitatively, we traced the trajectory that each trained model follows both in simulation and on the real robot.
In simulation, we took the LIBERO task ``close the bottom drawer of the cabinet'' and traced the end-effector over ten episodes per method.
On the real robot, we took \emph{Stack Cups} and traced the end-effector over one episode per method.

Figure~\ref{fig:strategy} (top) shows that the base policy puts the bowl into the drawer before closing it, although the task only requires closing the drawer.
This follows from the range of tasks its training data covers, and leaves the policy solving the task inefficiently.
DSRL exhibits similar behavior, as its optimization is confined to the base policy's distribution.
This clearly reveals the limitation of remaining within the base policy's distribution.
Residual RL stays close to the behavior of the base policy as well, but its trace shows a visible jitter.
Without an anchor, its residual is optimized over the whole action space, so it drifts away from the base action, and adding two actions that no longer agree produces the jitter~\cite{yu2026beyondresidual}. In contrast,  SRS  arrives at a behavior the base policy does not have, and its refinement therefore moves beyond the base policy distribution and settles on an efficient behavior that reaches the goal without detouring shown by the base policy.

The same pattern holds in Figure~\ref{fig:strategy} (bottom).
In this environment, the base policy picks up the yellow cup and places it on the blue one, but it then tends to knock the cups over on its way to the red one.
DSRL and Residual RL each improve on the base policy through online RL, and both end up picking up the red cup and stacking it on the blue one as well. In contrast,
SRS arrives at a different strategy, in which it places the red cup on the yellow one first and then picks the two cups together to stack them on the blue cup, rather than stacking one cup at a time.
Refinement again reaches a behavior that was out of the base policy's range, and shortens the trajectory.

\subsubsection{Selection over the Training}

\begin{figure}[t]
\centering
\includegraphics[width=0.9\columnwidth]{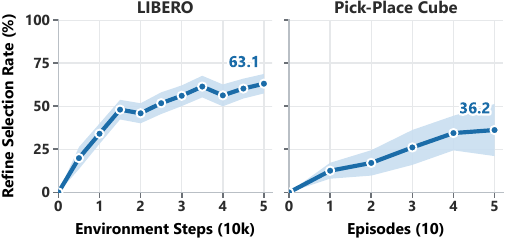}
\vspace{-1mm}
\caption{Selection rate of the refined action during online training on LIBERO (left) and the real robot \textit{Pick-Place Cube} task (right).
The line is the mean, and the shaded band is the standard deviation.}
\label{fig:selection}
\vspace{-4mm}
\end{figure}

As found in the analysis above, refinement can deviate from the distribution of the base policy and act outside it.
The selection stage of SRS evaluates the candidates by their action values and executes the better of the base action and the refined one.
To examine how selection evolves over the course of online training, we measured the rate at which the refined action is executed, both on the LIBERO benchmark and on the real robot.

Figure~\ref{fig:selection} shows that the selection rate of the refined action increases as the training progresses.
The rate is higher on LIBERO, where the base policy is weaker, and lower on \emph{Pick-Place Cube}, where it is already competent. This suggests that the refined action is utilized more frequently where the base policy is less competent.
Since the refine policy is initially untrained, the base action is predominantly executed early in training. As the refine policy improves, its selection rate steadily increases.
This dynamic selection allows SRS to preserve the competence of the base policy while progressively introducing refined actions, leading to sample-efficient online learning.

\subsection{Ablation Studies}
\label{sec:ablation}

\subsubsection{Refinement}
As shown in Section~\ref{sec:behavior}, refinement, a key component of SRS, allows the policy to learn behavior outside the range of the base policy.
To examine its benefits, we evaluated a variant (denoted as \emph{w/ residual}) that replaces our refinement with the conventional residual method while keeping the value-based selection unchanged. Although not identical, this variant aligns with recent methods that combine steering with the residual method~\cite{su2026rfs,zhu2026usr}.
Table~\ref{tab:gate} reports the result of this variant.
Compared to the baselines in Table~\ref{tab:main}, the variant \emph{w/ residual} outperforms both DSRL and Residual RL, which agrees with the recent finding that combining steering with the residual method is beneficial, although in our variant the value-based selection is partly responsible for this gain.
Nevertheless, its performance remains below that of SRS on both benchmarks. This is consistent with the observation that the residual method is limited by a bound that applies uniformly to every state. In contrast, SRS refines the entire action rather than adding a bounded increment to it, thereby enabling it to reach higher performance.

\subsubsection{Selection and Alignment}
In the selection stage, SRS chooses between the steered and refined actions by their action values, which come from two value functions aligned to the same scale.
To measure the contribution of each part, we evaluate a variant that always executes the refined action (\emph{w/o Select}) and a variant that trains the two value functions independently (\emph{w/o alignment}), with the latent-space value function trained by~\eqref{eq:noise-critic}.

\begin{table}[t]
\centering
\caption{Ablation of the components of SRS. \emph{w/ residual} replaces the
refine policy with a residual, \emph{w/o Select} always executes
the refined action, and \emph{w/o alignment} trains the two value functions
independently.}
\label{tab:gate}
\normalsize
\setlength{\tabcolsep}{8pt}
\renewcommand{\arraystretch}{1.2}
\begin{tabular}{lr@{}lr@{}l}
\toprule
Method & \multicolumn{2}{c}{LIBERO} & \multicolumn{2}{c}{SimplerEnv} \\
\midrule
\textbf{SRS (ours)} & \multicolumn{2}{c}{\textbf{80.6\%}} & \multicolumn{2}{c}{\textbf{71.3\%}} \\
w/ residual & 75.5\% & \drop{5.1} & 64.3\% & \drop{7.0} \\
\cmidrule(lr){1-5}
w/o Select & 73.8\% & \drop{6.8} & 66.2\% & \drop{5.1} \\
w/o alignment & 68.2\% & \drop{12.4} & 62.8\% & \drop{8.5} \\
\bottomrule
\end{tabular}
\vspace{-2mm}
\end{table}

Table~\ref{tab:gate} shows that both parts of the selection stage contribute to the gain.
Without selection, the method unconditionally executes the refined action regardless of its value, which degrades performance.
Since the refine policy is untrained and produces suboptimal actions early on, forcing their execution impairs online data collection and causes \emph{w/o Select} to underperform SRS.
Omitting alignment (\emph{w/o alignment}) degrades performance even further, since the two value functions are not guaranteed to be aligned.
These results demonstrate that neither component is sufficient on its own, and that the two work together to produce the gain.

\section{Conclusions}

We presented SRS, a new way to improve a frozen generative policy with online RL that leaves the pretrained base policy untouched.
SRS learns a latent policy that steers what the base policy proposes and a refine policy that maps that proposal to a second candidate in the action space, and executes whichever of the two has the higher value.
Across two standard simulation benchmarks and two real robot manipulation tasks, SRS significantly improves the success rate of the base policy over prior methods that leave the policy frozen.
Our analysis confirms that refinement learns behaviors the base policy cannot produce, and value-based selection executes refined actions when beneficial.

However, learning and training in both the latent space and the action space, SRS requires more computation.
At inference, it also has to refine and then select before an action is executed, which may become a limitation where real-time control is critical.
We nevertheless believe that such a modular adaptation framework is increasingly vital as robot foundation models grow in scale, offering a practical path to improve them without end-to-end retraining.

\bibliographystyle{IEEEtran}
\bibliography{refs}

@IEEEtranBSTCTL{IEEEexample:BSTcontrol,
  CTLuse_forced_etal       = "yes",
  CTLmax_names_forced_etal = "15",
  CTLnames_show_etal       = "15",
}

@inproceedings{chi2023diffusion,
  author={Chi, Cheng and Xu, Zhenjia and Feng, Siyuan and Cousineau, Eric and Du, Yilun and Burchfiel, Benjamin and Tedrake, Russ and Song, Shuran},
  title     = {Diffusion Policy: Visuomotor Policy Learning via Action Diffusion},
  booktitle = {RSS},
  year      = {2023},
}

@inproceedings{zhao2023act,
  author    = {Zhao, Tony Z. and Kumar, Vikash and Levine, Sergey and
               Finn, Chelsea},
  title     = {Learning Fine-Grained Bimanual Manipulation with Low-Cost Hardware},
  booktitle = {RSS},
  year      = {2023},
}

@inproceedings{black2024pi0,
  author={Black, Kevin and Brown, Noah and Driess, Danny and Esmail, Adnan and Equi, Michael and Finn, Chelsea and Fusai, Niccolo and Groom, Lachy and Hausman, Karol and Ichter, Brian and others},
  title   = {{$\pi_0$}: A Vision-Language-Action Flow Model for General Robot Control},
  booktitle = {RSS},
  year    = {2025},
}

@inproceedings{intelligence2025pi05,
  author={{Physical Intelligence} and Black, Kevin and Brown, Noah and Darpinian, James and Dhabalia, Karan and Driess, Danny and Esmail, Adnan and Equi, Michael and Finn, Chelsea and Fusai, Niccolo and others},
  title   = {{$\pi_{0.5}$}: A Vision-Language-Action Model with Open-World Generalization},
  booktitle = {CoRL},
  year    = {2025},
}

@inproceedings{kim2024openvla,
  author={Kim, Moo Jin and Pertsch, Karl and Karamcheti, Siddharth and Xiao, Ted and Balakrishna, Ashwin and Nair, Suraj and Rafailov, Rafael and Foster, Ethan and Lam, Grace and Sanketi, Pannag and others},
  title     = {{OpenVLA}: An Open-Source Vision-Language-Action Model},
  booktitle = {CoRL},
  year      = {2024},
}

@article{nvidia2025gr00t,
  author={Bjorck, Johan and Casta{\~n}eda, Fernando and Cherniadev, Nikita and Da, Xingye and Ding, Runyu and Fan, Linxi and Fang, Yu and Fox, Dieter and Hu, Fengyuan and Huang, Spencer and others},
  title   = {{GR00T N1}: An Open Foundation Model for Generalist Humanoid Robots},
  journal = {arXiv preprint arXiv:2503.14734},
  year    = {2025},
}

@inproceedings{li2024simplerenv,
  author={Li, Xuanlin and Hsu, Kyle and Gu, Jiayuan and Pertsch, Karl and Mees, Oier and Walke, Homer Rich and Fu, Chuyuan and Lunawat, Ishikaa and Sieh, Isabel and Kirmani, Sean and others},
  title     = {Evaluating Real-World Robot Manipulation Policies in Simulation},
  booktitle = {CoRL},
  year      = {2024},
}

@software{knight2024soarm,
  author = {Knight, Rob and Kooijmans, Pepijn and Cadene, Remi and Alibert, Simon and Aractingi, Michel and Aubakirova, Dana and Zouitine, Adil and Martino, Russi and Palma, Steven and Pascal, Caroline and Wolf, Thomas},
  title = {Standard Open {SO-100} \& {SO-101} Arms},
  url = {https://github.com/TheRobotStudio/SO-ARM100},
  year = {2024}
}

@inproceedings{liu2023libero,
  author = {Liu, Bo and Zhu, Yifeng and Gao, Chongkai and Feng, Yihao and Liu, Qiang and Zhu, Yuke and Stone, Peter},
  title     = {{LIBERO}: Benchmarking Knowledge Transfer for Lifelong Robot Learning},
  booktitle = {NeurIPS},
  year      = {2023},
}

@book{sutton2018rl,
  author    = {Sutton, Richard S. and Barto, Andrew G.},
  title     = {Reinforcement Learning: An Introduction},
  edition   = {2nd},
  publisher = {MIT Press},
  address   = {Cambridge, MA, USA},
  year      = {2018},
}

@article{luo2025hilserl,
  title={Precise and dexterous robotic manipulation via human-in-the-loop reinforcement learning},
  author={Luo, Jianlan and Xu, Charles and Wu, Jeffrey and Levine, Sergey},
  journal = {Science Robotics},
  year    = {2025},
}

@inproceedings{lipman2023flow,
  author={Lipman, Yaron and Chen, Ricky T. Q. and Ben-Hamu, Heli and Nickel, Maximilian and Le, Matt},
  title     = {Flow Matching for Generative Modeling},
  booktitle = {ICLR},
  year      = {2023},
}

@inproceedings{fujimoto2021minimalist,
  author={Fujimoto, Scott and Gu, Shixiang Shane},
  title     = {A Minimalist Approach to Offline Reinforcement Learning},
  booktitle = {NeurIPS},
  year      = {2021},
}

@inproceedings{pi2025pistar,
  author={Amin, Ali and Aniceto, Raichelle and Balakrishna, Ashwin and Black, Kevin and Conley, Ken and Connors, Grace B. and Darpinian, James and Dhabalia, Karan and {Di Carlo}, Jared and others},
  title     = {{$\pi^{*}_{0.6}$}: A {VLA} That Learns from Experience},
  booktitle = {RSS},
  year      = {2026},
}

@inproceedings{kwok2025robomonkey,
  author={Kwok, Jacky and Agia, Christopher and Sinha, Rohan and Foutter, Matt and Li, Shulu and Stoica, Ion and Mirhoseini, Azalia and Pavone, Marco},
  title   = {{RoboMonkey}: Scaling Test-Time Sampling and Verification for
             Vision-Language-Action Models},
  booktitle = {CoRL},
  year    = {2025},
}

@article{mark2024policyagnostic,
  author={Mark, Max Sobol and Gao, Tian and Sampaio, Georgia Gabriela and Srirama, Mohan Kumar and Sharma, Archit and Finn, Chelsea and Kumar, Aviral},
  title   = {Policy Agnostic {RL}: Offline {RL} and Online {RL} Fine-Tuning of Any Class and Backbone},
  journal = {arXiv preprint arXiv:2412.06685},
  year    = {2024},
}

@inproceedings{luo2025serl,
  author={Luo, Jianlan and Hu, Zheyuan and Xu, Charles and Tan, You Liang and Berg, Jacob and Sharma, Archit and Schaal, Stefan and Finn, Chelsea and Gupta, Abhishek and Levine, Sergey},
  title     = {{SERL}: A Software Suite for Sample-Efficient Robotic
               Reinforcement Learning},
  booktitle = {ICRA},
  year      = {2024},
}

@article{shukor2025smolvla,
  author={Shukor, Mustafa and Aubakirova, Dana and Capuano, Francesco and Kooijmans, Pepijn and Palma, Steven and Zouitine, Adil and Aractingi, Michel and Pascal, Caroline and Russi, Martino and Marafioti, Andres and others},
  title   = {{SmolVLA}: A Vision-Language-Action Model for Affordable and
             Efficient Robotics},
  journal = {arXiv preprint arXiv:2506.01844},
  year    = {2025},
}

@inproceedings{guo2025irevla,
  author={Guo, Yanjiang and Zhang, Jianke and Chen, Xiaoyu and Ji, Xiang and Wang, Yen-Jen and Hu, Yucheng and Chen, Jianyu},
  title     = {Improving Vision-Language-Action Model with Online Reinforcement Learning},
  booktitle = {ICRA},
  year      = {2025},
}

@article{chen2025pirl,
  author={Chen, Kang and Liu, Zhihao and Zhang, Tonghe and Guo, Zhen and Xu, Si and Lin, Hao and Zang, Hongzhi and Li, Xiang and Zhang, Quanlu and Yu, Zhaofei and Fan, Guoliang and others},
  title   = {{$\pi_{\mathrm{RL}}$}: Online {RL} Fine-tuning for Flow-based
             Vision-Language-Action Models},
  journal = {arXiv preprint arXiv:2510.25889},
  year    = {2025},
}

@inproceedings{lyu2025rlft,
  author={Lyu, Mingyang and Sun, Yinqian and Lin, Erliang and Li, Huangrui and Chen, Ruolin and Zhao, Feifei and Zeng, Yi},
  title     = {Reinforcement Fine-Tuning of Flow-Matching Policies for
               Vision-Language-Action Models},
  booktitle = {ICRA},
  year      = {2026},
}

@inproceedings{liu2025flowgrpo,
  author={Liu, Jie and Liu, Gongye and Liang, Jiajun and Li, Yangguang and Liu, Jiaheng and Wang, Xintao and Wan, Pengfei and Zhang, Di and Ouyang, Wanli},
  title   = {{Flow-GRPO}: Training Flow Matching Models via Online {RL}},
  booktitle = {NeurIPS},
  year    = {2025},
}

@inproceedings{li2026simplevla,
  author={Li, Haozhan and Zuo, Yuxin and Yu, Jiale and Zhang, Yuhao and Yang, Zhaohui and Zhang, Kaiyan and Zhu, Xuekai and Zhang, Yuchen and Chen, Tianxing and Cui, Ganqu and others},
  title     = {{SimpleVLA-RL}: Scaling {VLA} Training via Reinforcement Learning},
  booktitle = {ICLR},
  year      = {2026},
}

@article{lu2025vla,
  author={Lu, Guanxing and Guo, Wenkai and Zhang, Chubin and Zhou, Yuheng and Jiang, Haonan and Gao, Zifeng and Tang, Yansong and Wang, Ziwei},
  title   = {{VLA-RL}: Towards Masterful and General Robotic Manipulation with
             Scalable Reinforcement Learning},
  journal = {arXiv preprint arXiv:2505.18719},
  year    = {2025},
}

@article{deng2025survey,
  author = {Haoyuan Deng  and Zhenyu Wu  and Haichao Liu  and Wenkai Guo  and Yuquan Xue  and Ziyu Shan  and Chuanrui Zhang  and Bofang Jia  and Yuan Ling  and Guanxing Lu  and Ziwei Wang },
  title   = {A Survey on Reinforcement Learning of Vision-Language-Action Models
             for Robotic Manipulation},
  journal = {TechRxiv preprint},
  year    = {2025},
}

@inproceedings{wang2023dql,
  author={Zhendong Wang and Jonathan J Hunt and Mingyuan Zhou},
  title     = {Diffusion Policies as an Expressive Policy Class for Offline
               Reinforcement Learning},
  booktitle = {ICLR},
  year      = {2023},
}

@inproceedings{ren2024dppo,
    author={Ren, Allen Z. and Lidard, Justin and Ankile, Lars L. and Simeonov, Anthony and Agrawal, Pulkit and Majumdar, Anirudha and Burchfiel, Benjamin and Dai, Hongkai and Simchowitz, Max},
  title     = {Diffusion Policy Policy Optimization},
  booktitle = {ICLR},
  year      = {2025},
}

@inproceedings{psenka2024qsm,
  author={Psenka, Michael and Escontrela, Alejandro and Abbeel, Pieter and Ma, Yi},
  title   = {Learning a Diffusion Model Policy from Rewards via Q-Score Matching},
  booktitle = {ICML},
  year    = {2024},
}

@inproceedings{nakamoto2024vgps,
  author    = {Mitsuhiko Nakamoto and Oier Mees and Aviral Kumar and Sergey Levine},
  title     = {Steering Your Generalists: Improving Robotic Foundation Models via
               Value Guidance},
  booktitle = {CoRL},
  year      = {2024},
}

@inproceedings{wagenmaker2025dsrl,
  author    = {Wagenmaker, Andrew and Nakamoto, Mitsuhiko and Zhang, Yunchu and Park, Seohong and Yagoub, Waleed and Nagabandi, Anusha and Gupta, Abhishek and Levine, Sergey},
  title   = {Steering Your Diffusion Policy with Latent Space Reinforcement Learning},
  booktitle = {CoRL},
  year    = {2025},
}

@inproceedings{yuan2024policydecorator,
  author={Xiu Yuan and Tongzhou Mu and Stone Tao and Yunhao Fang and Mengke Zhang and Hao Su},
  title     = {Policy Decorator: Model-Agnostic Online Refinement for Large Policy Model},
  booktitle = {ICLR},
  year      = {2025},
}

@inproceedings{ankile2025resip,
  author={Lars Ankile and Anthony Simeonov and Idan Shenfeld and Marcel Torne and Pulkit Agrawal},
  title     = {From Imitation to Refinement: Residual {RL} for Precise Assembly},
  booktitle = {ICRA},
  year      = {2025},
}

@inproceedings{xiao2026pld,
  author={Wenli Xiao and Haotian Lin and Andy Peng and Haoru Xue and Tairan He and Zhengyi Luo and Yuqi Xie and Fengyuan Hu and Linxi Fan and Guanya Shi and Yuke Zhu},
  title     = {Self-Improving Vision-Language-Action Models with Data Generation
               via Residual {RL}},
  booktitle = {ICLR},
  year      = {2026},
}

@inproceedings{dong2025expo,
  author={Perry Dong and Qiyang Li and Dorsa Sadigh and Chelsea Finn},
  title   = {{EXPO}: Stable Reinforcement Learning with Expressive Policies},
  booktitle = {ICLR},
  year    = {2026},
}

@inproceedings{xu2026rltoken,
  author={Charles Xu and Jost Tobias Springenberg and Michael Equi and Ali Amin and Adnan Esmail and Sergey Levine and Liyiming Ke},
  title   = {{RL} Token: Bootstrapping Online {RL} with Vision-Language-Action
             Models},
  booktitle = {CoRL},
  year    = {2026},
}

@inproceedings{johannink2019residual,
  author={Tobias Johannink and Shikhar Bahl and Ashvin Nair and Jianlan Luo and Avinash Kumar and Matthias Loskyll and Juan Aparicio Ojea and Eugen Solowjow and Sergey Levine},
  title     = {Residual Reinforcement Learning for Robot Control},
  booktitle = {ICRA},
  year      = {2019},
}

@article{haarnoja2018sacapps,
  author={Tuomas Haarnoja and Aurick Zhou and Kristian Hartikainen and George Tucker and Sehoon Ha and Jie Tan and Vikash Kumar and Henry Zhu and Abhishek Gupta and Pieter Abbeel and Sergey Levine},
  title   = {Soft Actor-Critic Algorithms and Applications},
  journal = {arXiv preprint arXiv:1812.05905},
  year    = {2018},
}

@inproceedings{chen2025conrft,
  author={Yuhui Chen and Shuai Tian and Shugao Liu and Yingting Zhou and Haoran Li and Dongbin Zhao},
  title   = {{ConRFT}: A Reinforced Fine-Tuning Method for {VLA} Models via
             Consistency Policy},
  booktitle = {RSS},
  year    = {2025},
}

@inproceedings{hu2025flare,
  author={Jiaheng Hu and Rose Hendrix and Ali Farhadi and Aniruddha Kembhavi and Roberto Martin-Martin and Peter Stone and Kuo-Hao Zeng and Kiana Ehsani},
  title     = {{FLaRe}: Achieving Masterful and Adaptive Robot Policies with
               Large-Scale Reinforcement Learning Fine-Tuning},
  booktitle = {ICRA},
  year      = {2025},
}

@inproceedings{liu2025whatcanrl,
  author={Jijia Liu and Feng Gao and Bingwen Wei and Xinlei Chen and Qingmin Liao and Yi Wu and Chao Yu and Yu Wang},
  title   = {What Can {RL} Bring to {VLA} Generalization? An Empirical Study},
  booktitle = {NeurIPS},
  year    = {2025},
}

@inproceedings{kwok2026verification,
  title={Scaling Verification Can Be More Effective than Scaling Policy Learning for Vision-Language-Action Alignment},
  author={Jacky Kwok and Xilun Zhang and Mengdi Xu and Yuejiang Liu and Azalia Mirhoseini and Chelsea Finn and Marco Pavone},
  booktitle={ECCV},
  year={2026},
}

@inproceedings{khazatsky2024droid,
  author={Alexander Khazatsky and Karl Pertsch and Suraj Nair and Ashwin Balakrishna and Sudeep Dasari and Siddharth Karamcheti and Soroush Nasiriany and Mohan Kumar Srirama and Lawrence Yunliang Chen and Kirsty Ellis and Peter David Fagan and Joey Hejna and Masha Itkina and Marion Lepert and Yecheng Jason Ma and Patrick Tree Miller and Jimmy Wu and Suneel Belkhale and Shivin Dass and Huy Ha and Arhan Jain and Abraham Lee and Youngwoon Lee and Marius Memmel and Sungjae Park and Ilija Radosavovic and Kaiyuan Wang and Albert Zhan and Kevin Black and Cheng Chi and Kyle Beltran Hatch and Shan Lin and Jingpei Lu and Jean Mercat and Abdul Rehman and Pannag R Sanketi and Archit Sharma and Cody Simpson and Quan Vuong and Homer Rich Walke and Blake Wulfe and Ted Xiao and Jonathan Heewon Yang and Arefeh Yavary and Tony Z. Zhao and Christopher Agia and Rohan Baijal and Mateo Guaman Castro and Daphne Chen and Qiuyu Chen and Trinity Chung and Jaimyn Drake and Ethan Paul Foster and Jensen Gao and Vitor Guizilini and David Antonio Herrera and Minho Heo and Kyle Hsu and Jiaheng Hu and Muhammad Zubair Irshad and Donovon Jackson and Charlotte Le and Yunshuang Li and Kevin Lin and Roy Lin and Zehan Ma and Abhiram Maddukuri and Suvir Mirchandani and Daniel Morton and Tony Nguyen and Abigail O'Neill and Rosario Scalise and Derick Seale and Victor Son and Stephen Tian and Emi Tran and Andrew E. Wang and Yilin Wu and Annie Xie and Jingyun Yang and Patrick Yin and Yunchu Zhang and Osbert Bastani and Glen Berseth and Jeannette Bohg and Ken Goldberg and Abhinav Gupta and Abhishek Gupta and Dinesh Jayaraman and Joseph J Lim and Jitendra Malik and Roberto Martín-Martín and Subramanian Ramamoorthy and Dorsa Sadigh and Shuran Song and Jiajun Wu and Michael C. Yip and Yuke Zhu and Thomas Kollar and Sergey Levine and Chelsea Finn},
  title   = {{DROID}: A Large-Scale In-the-Wild Robot Manipulation Dataset},
  booktitle = {RSS},
  year    = {2024},
}

@inproceedings{park2025fql,
  author={Seohong Park and Qiyang Li and Sergey Levine},
  title     = {Flow {Q}-Learning},
  booktitle = {ICML},
  year      = {2025},
}

@article{yu2026beyondresidual,
  author={Dongjie Yu and Kun Lei and Zhennan Jiang and Jia Pan and Huazhe Xu},
  title     = {Beyond Action Residuals: Real-World Robot Policy Steering via
               Bottleneck Latent Reinforcement Learning},
  journal   = {IEEE Transactions on Robot Learning},
  note      = {to appear},
  year      = {2026},
}

@article{ankile2025resfit,
  author={Lars Ankile and Zhenyu Jiang and Rocky Duan and Guanya Shi and Pieter Abbeel and Anusha Nagabandi},
  title     = {Residual Off-Policy {RL} for Finetuning Behavior Cloning Policies},
  journal   = {arXiv preprint arXiv:2509.19301},
  year      = {2025},
}

@inproceedings{sohldickstein2015diffusion,
  author={Jascha Sohl-Dickstein and Eric A. Weiss and Niru Maheswaranathan and Surya Ganguli},
  title     = {Deep Unsupervised Learning using Nonequilibrium Thermodynamics},
  booktitle = {ICML},
  year      = {2015},
}

@inproceedings{su2026rfs,
  author={Entong Su and Tyler Westenbroek and Anusha Nagabandi and Abhishek Gupta},
  title     = {{RFS}: Reinforcement Learning with Residual Flow Steering for Dexterous Manipulation},
  booktitle = {ICLR},
  year      = {2026},
}

@inproceedings{zhu2026usr,
  author={Zhengbang Zhu and Ziyan Li and Xiu Yuan and Hanbo Zhang and Yuxiao Liu and Chongjie Zhang and Yong Yu and Weinan Zhang and Minghuan Liu},
  title     = {Unified Latent Steering and Residual Refinement for Online
               Improvement of Diffusion Policy Models},
  booktitle = {ICML Workshop on Decision-Making from Offline Datasets to Online Adaptation: Black-Box Optimization to Reinforcement Learning},
  year      = {2026},
}

\end{document}